%% file: main.tex
\documentclass[sigconf,10pt]{acmart}

\setcopyright{none}
\renewcommand\footnotetextcopyrightpermission[1]{}

\usepackage{amsmath}
\usepackage{algorithm,algorithmic}
\usepackage{siunitx}
\usepackage{graphicx}
\usepackage{booktabs}
\usepackage{xcolor}
\usepackage{colortbl}
\def\BibTeX{{\rm B\kern-.05em{\sc i\kern-.025em b}\kern-.08em
    T\kern-.1667em\lower.7ex\hbox{E}\kern-.125emX}}

\usepackage{xspace}
\usepackage{textcomp}
\newcommand{\name}{\texttt{RT-Glance}\xspace}
\newcounter{finding}

\title{\name: Context-Aware Adaptive Reasoning for Driving VLAs}

\author{Bimal Thapa Magar}
\email{bthapama@ttu.edu}
\affiliation{%
  \institution{Texas Tech University}
  \city{Lubbock}
  \state{Texas}
  \country{USA}}

\author{Dawei Chen}
\email{dawei.chen1@toyota.com}
\affiliation{%
  \institution{Toyota InfoTech Labs}
  \city{Mountain View}
  \state{California}
  \country{USA}}

\author{Yingcong Li}
\email{yingcong.li@njit.edu}
\affiliation{%
  \institution{NJIT}
  \city{Newark}
  \state{New Jersey}
  \country{USA}}

\author{Qingzhao Zhang}
\email{qzzhang@arizona.edu}
\affiliation{%
  \institution{University of Arizona}
  \city{Tucson}
  \state{Arizona}
  \country{USA}}

\author{Liangkai Liu}
\email{liangkai.liu@ttu.edu}
\affiliation{%
  \institution{Texas Tech University}
  \city{Lubbock}
  \state{Texas}
  \country{USA}}

\begin{document}

\input{contents/0_Abstract}

\maketitle

\section{Introduction}
\input{contents/1_Introduction}

\section{Background and Motivation}
\label{sec:bacgkround-motivation}

\input{contents/2_BackgorundMotivation}

\section{Empirical Studies}
\label{sec:empirical-studies}
\input{contents/3_EmpiricalStudies}

\vspace{-2mm}
\section{System Design}
\label{sec:system-design}
\input{contents/4_Design}

\section{Implementation}
\label{sec:implementation}
\input{contents/5_Implementation}

\section{Evaluation}
\label{sec:evaluation}
\input{contents/6_Evaluation}

\section{Related Work}
\input{contents/7_RelatedWork}

\vspace{-2mm}
\section{Conclusion}
\input{contents/8_Conculsion}

\vspace{-2mm}
\section*{Use of Generative AI}
The authors used large language model assistants to proofread the text;
they did the work, checked every number and citation against the
experimental records, and took full responsibility for the content.

\newpage

\bibliographystyle{ACM-Reference-Format}
\bibliography{refs}

\appendix
\section*{Appendix}
\input{contents/9_Appendix}
\end{document}

%% file: contents/0_Abstract.tex
\providecommand{\rev}[1]{\textcolor{blue}{#1}}
\begin{abstract}
Vision-language-action (VLA) models offer a promising paradigm for autonomous driving. However, their high inference latency hinders real-time deployment on edge devices: a \SI{10}{Hz} planner allows \SI{100}{ms} per step, but Alpamayo-R1 takes \SI{172}{ms} on an H100 GPU even with FlashDrive, the state-of-the-art acceleration pipeline. 
Existing driving VLAs perform context-agnostic computation, 
processing all camera views at every step regardless of their 
relevance to the driving task. Our key insight is that the amount 
and spatial distribution of visual information required for accurate 
planning vary significantly across driving contexts, presenting 
an untapped opportunity for inference optimization.

We present \name{}, a lightweight framework that adapts reasoning VLA computation to the driving context. Unlike existing acceleration techniques, \name{} determines 
where computation is needed before processing new frames. It projects a corridor along the model's previous trajectory into each camera, encodes only the cameras that see it, and refreshes the tokens that a small learned scorer ranks highest. All other tokens stay stale rather than removed, so the model still sees the whole scene. Because a wrong plan could then keep itself from being corrected, \name{} bounds every token's age and refreshes the whole scene at low speed. 
We evaluate \name{} on three Alpamayo models ranging from 
2B to 10B parameters across server and edge GPUs. On an H100, \name{} runs Alpamayo-R1 and Alpamayo~1.5 in about \SI{81}{ms} per step and meets the deadline in 99\% of the steps, $2.1\times$ faster than FlashDrive without accuracy degradation on Alpamayo~1.5 and Alpamayo-R1. On a Jetson AGX Thor, it speeds up Alpamayo~2 Edge by 2.7$\times$ with no accuracy loss.
These results demonstrate that driving context provides a 
new and complementary dimension for VLA inference optimization, 
improving the latency--accuracy trade-off toward real-time 
deployment on resource-constrained edge devices.
\end{abstract}

%% file: contents/1_Introduction.tex
\providecommand{\rev}[1]{\textcolor{blue}{#1}}
\begin{figure}[!t]
  \centering
  \includegraphics[width=\columnwidth]{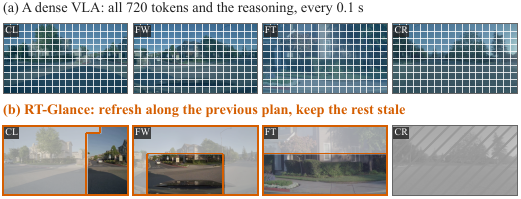}
  \caption{One window of Alpamayo-R1 on a real drive. (a)~A dense VLA
  recomputes all 720 visual tokens and its reasoning in every window.
  (b)~\name refreshes the cameras and tokens based on the context; the rest reuse their older KV entries.}
  \label{fig:problem_framing}
\end{figure}

Vision-language-action (VLA) models have recently emerged as a new approach to autonomous driving~\cite{hwang2025emma, tian2024drivevlm, zhou2025autovla, fu2025orion}, and industry has begun to release them openly, such as NVIDIA's Alpamayo models~\cite{nvidia2025alpamayor1}. Built on pretrained vision-language models, a single VLA maps camera images to a driving trajectory, and reasoning VLAs also explain each decision in text. Their world knowledge from pretraining helps them generalize to long-tail scenarios, the rare cases where end-to-end planners trained by imitation learning often fail~\cite{nvidia2025alpamayor1}.
To drive a car, however, a VLA must run in real time on an edge device, because the car acts on each plan while the world keeps moving. At \SI{50}{km/h}, the car moves \SI{1.4}{m} every \SI{100}{ms}, so a late plan was made for a scene that has already changed. A planner at \SI{10}{Hz} therefore has a deadline of \SI{100}{ms} per step.

Today's driving VLAs miss this deadline by a wide margin. Alpamayo-R1 takes \SI{830}{ms} per step on an NVIDIA H100 GPU.
Its latency has two main sources.
\emph{(1)~Perception.} At every step, the model encodes the newest frame of every camera into visual tokens and runs the language model over all of them. With four cameras, this is 720 new tokens per step.
\emph{(2)~Reasoning.} The model then writes its reasoning one token at a time before it computes the trajectory, which takes two-thirds of each step.
Recent work makes each stage cheaper by reusing the key-value (KV) entries of past frames, decoding the reasoning speculatively, or cutting the steps of the action head~\cite{li2026flashdrive,dinh2026reasoningspec,gu2026fastdrivecot,jeon2026latency}. FlashDrive~\cite{li2026flashdrive}, the state of the art, combines several of these and still takes \SI{172}{ms} on the same GPU; on an embedded Jetson Thor, it is five to six times slower~\cite{li2026flashdrive}.
These methods do the same work at every step, whether the car cruises on an empty road or turns at a busy junction.
Other methods do less work by pruning visual tokens~\cite{cao2026fastdrivevla,xiong2026prune2drive,huang2025litevlm} or by training the model to choose when to reason~\cite{zhou2025autovla,zou2026steer}. However, a pruned token is lost to the model, and a learned choice requires training a new VLA.

Our key insight is that the \emph{driving context} decides how much of this work a step needs, and that the model's previous plan gives this context before the step begins.
Human drivers work the same way: they look where the car is about to go~\cite{land1994steer,palazzi2019dreyeve} and think hard only when the situation calls for it~\cite{kahneman2011thinking}.
Our empirical studies on Alpamayo-R1 and Alpamayo~1.5 show that a driving VLA can do so as well (\S\ref{sec:empirical-studies}).
The context matters in two ways: it decides where the model must look, and whether it must reason.
For perception, with every token one frame stale, the plan moves by \SI{0.7}{cm} when the car stands and by \SI{61}{cm} when it turns, and the tokens along the planned path, one third of all tokens, account for 57\% of this effect.
For reasoning, skipping it raises the average displacement error (ADE) of Alpamayo-R1 by only 3\%, and the cost lies in the steps where the car must stop or slow down.
In both cases, what matters is what the car does, which is known before each step; what surrounds the car, such as traffic lights or other road users, changes the cost of stale input little (\S~\ref{sec:design-context}).

We present \name{}, a lightweight, context-aware framework that uses the previous plan to decide what a VLA recomputes at each step. \name{} encodes only the cameras that see the planned path and refreshes only the visual tokens along it, while all other tokens reuse the KV entries of an older frame (Fig.~\ref{fig:problem_framing}). It skips the reasoning and runs the action head in one pass.
The amount of computation thus adapts to the context: \name{} refreshes few tokens when the path ahead is narrow, more when the car turns, and the whole scene when the car is slow.
This design faces three technical challenges.

\emph{Challenge 1. What should a step refresh before it has seen the new frames?}
The decision must be made from what is known before the frames are encoded, and within a few milliseconds.
\name{} moves the previous trajectory to the car's current position and builds a \emph{corridor} around it: the space the car will pass through, one car wide plus a margin.
It projects the corridor into each camera with the camera's calibration. A camera that sees the corridor is encoded, and the others are skipped; the number of tokens the corridor covers sets the budget of tokens to refresh.
A small learned \emph{Scorer} then ranks the tokens by how likely each is to move the plan and selects the budget's worth. It captures 62\% of the effect of staleness, against 57\% for the corridor alone, and the whole selection only takes about \SI{6}{ms}.

\emph{Challenge 2. How can \name{} keep a selection driven by the plan from misleading the plan?}
The selection forms a feedback loop: the plan decides what is refreshed, and what is refreshed shapes the next plan.
A wrong plan refreshes only the tokens that agree with it, and when the car slows down, its corridor shrinks, and the scene goes stale just when the car must decide to move again.
\name{} therefore keeps unselected tokens stale rather than removing them, so the model still attends to the whole scene.
It then bounds staleness with three safeguards: it refreshes the oldest tokens at every step so that no token is more than two seconds old, it refreshes the whole scene when the car is slow, and it selects along a straight path ahead when the corridor covers no token.

\emph{Challenge 3. How can \name{} skip the reasoning without a less accurate plan?}
Our study shows that, outside the steps where the car must stop, the reasoning helps mainly by making the action head less random. Averaging several sampled trajectories does this better, but it multiplies the cost of the action head.
\name{} closes the reasoning at once by decoding its end token right after the prompt, with no change to the model.
It then runs the action head in one pass instead of four. One pass returns close to the average trajectory along the path at a quarter of the cost.


We implement \name{} on top of FlashDrive's streaming inference pipeline~\cite{li2026flashdrive}.
The selection is an input to the pipeline's CUDA graphs, so prefill runs only on the selected tokens while the others keep their cache positions.
The Scorer is an ensemble of gradient-boosted decision trees~\cite{friedman2001gbm}, trained in about a minute on a CPU with 50 clips outside the evaluation set. The VLA backbone is not retrained, and the action head uses the expert that FlashDrive fine-tuned for streaming.

We evaluate RT-Glance on three Alpamayo models
across server and edge GPUs with the PhysicalAI-AV dataset~\cite{nvidia2025physicalaiav}. 
\name{} is the only method that meets the \SI{100}{ms} deadline. It takes \SI{81}{ms} and \SI{82}{ms} per step and finishes 99\% of its steps in time, while FlashDrive (\SI{172}{ms} and \SI{174}{ms}) finishes none.
On Alpamayo~1.5, this speed costs no accuracy: the ADE of \name{} is \SI{1.47}{m}, against \SI{1.51}{m} for FlashDrive and \SI{1.50}{m} for the original model. On Alpamayo-R1, \name{} also holds the same level of accuracy as the original Alpamayo model and FlashDrive.
In closed-loop driving in AlpaSim~\cite{nvidia2025alpasim}, \name{} is $2.2\times$ faster than FlashDrive with small changes in driving quality.
For Alpamayo~2 Edge~\cite{nvidia2026alpamayo2edge}, the 2B model built for in-vehicle deployment, \name{} cuts the time per step by 2.7$\times$ on a Jetson AGX Thor and by $2.9\times$ on a consumer RTX 5060~Ti.

We make the following four contributions.
\begin{itemize}
    \vspace{-4mm}
  \item We empirically demonstrate that both visual computation and reasoning in driving VLAs are context-dependent: the sensitivity to stale visual inputs varies with driving maneuvers, while reasoning, which accounts for two-thirds of inference latency, is primarily beneficial in stopping scenarios (\S\ref{sec:empirical-studies}).
  \item We present \name{}, a lightweight, context-aware inference framework that exploits the previously planned trajectory to selectively refresh camera views and visual tokens, bounds token staleness, and adaptively skips reasoning (\S\ref{sec:system-design}).
  \item We integrate \name{} into FlashDrive's streaming inference pipeline without retraining the VLA backbone, requiring only a lightweight scorer trained in approximately one minute on a CPU (\S\ref{sec:implementation}).
  \item We evaluate \name{} on three Alpamayo models across server and edge GPUs. \name{} achieves a $2.1\times$ speedup over FlashDrive while meeting the \SI{100}{ms} deadline in 99\% of inference steps on an H100, and substantially accelerates Alpamayo~2 Edge on both Jetson AGX Thor and RTX 5060~Ti (\S\ref{sec:evaluation}).
\end{itemize}

%% file: contents/2_BackgorundMotivation.tex
\textbf{Background.} Fig.~\ref{fig:vla-driving-pipeline} shows how a vision-language-action (VLA) model drives from camera images to a trajectory and often explains its decision in text. It runs in a loop; at every step, which we call a \emph{window}, it reads the newest frames of several cameras along with a few past frames (1a). A vision encoder turns each image into visual tokens (1b, \emph{encode}). A language model, pretrained as a vision-language model, reads these tokens with a text prompt and stores their key-value (KV) entries (1c, \emph{prefill}). Then it writes short reasoning that tells what matters in the scene and why, one token at a time (2a, \emph{decode})~\cite{sima2024drivelm, tian2024drivevlm, hwang2025emma, nvidia2025alpamayor1}. Finally, an action head outputs the trajectory (2b--2c, \emph{action}): some models write the waypoints as text~\cite{hwang2025emma} or as action tokens~\cite{fu2025orion,nvidia2025alpamayor1}. With several cameras and past frames, a window holds thousands of visual tokens, far more than text tokens.

\textbf{Motivation.} Real-time driving needs each window to finish before the next one starts, and reasoning VLAs are far too slow for this. A planner at \SI{10}{Hz} has \SI{100}{ms} per window, yet without optimization Alpamayo~1.5-10B has end-to-end latency of $\SI{717}{ms}$~\cite{li2026flashdrive}. Current methods speed this up in three ways. They make each stage cheaper, by reusing the KV entries of past frames, decoding the reasoning speculatively or in parallel, cutting the steps of the action head and quantizing the weights~\cite{li2026flashdrive, dinh2026reasoningspec, jeon2026latency}; they compute less, by pruning visual tokens~\cite{cao2026fastdrivevla} or exiting the model early~\cite{hu2025deead}; or they run the large model less often~\cite{tian2024drivevlm, li2026think5hz}. Even combining several of these, FlashDrive still has an end-to-end latency of \SI{151}{ms}~\cite{li2026flashdrive}. Their common limit is that every window gets the same work regardless of the driving context. This paper instead asks what the context actually requires: which camera views matter, which visual tokens in the frames are useful, and whether the reasoning matters at all. Through these questions, we study the trade-off between end-to-end latency and accuracy in driving VLAs.

%% file: contents/3_EmpiricalStudies.tex
\subsection{Why context matters?}
\label{sec:empirical_context}
\begin{figure*}[t]
    \centering
    \includegraphics[width=\textwidth]{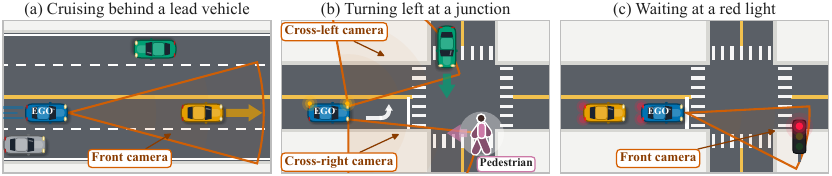}
    \caption{Three driving scenes and the camera views that see what matters in each. (a)~When cruising, the lead vehicle far ahead is in the front camera. (b)~When turning left at a junction, cross-traffic and a pedestrian are in the cross-left and cross-right cameras. (c)~When waiting at a red light, only the light needs watching.}
    \label{fig:empirical_context_illustration}
\end{figure*}

What a driving model needs to see depends on the context
(Fig.~\ref{fig:empirical_context_illustration}): when cruising behind another car, what matters is far ahead; when turning at a junction, it is to the sides; when waiting at a red light, little changes at all. We distinguish two kinds of context. The \emph{ego-motion context} is what the car does: its speed, and whether it stops, turns, or changes lanes. The car knows its context before every window, from its previous plan. The \emph{environment context} is what surrounds the car: other road users, traffic control, the road, the weather, and the light. The problem lies in the images, which have not yet been processed, when the model must decide what to recompute. Yet, a streaming VLA recomputes every token of every camera and writes new reasoning in every window, whatever the context.

\begin{figure}[t]
    \centering
    \includegraphics[width=\columnwidth]{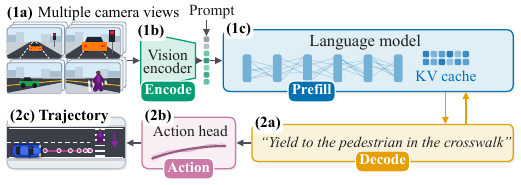}
    \caption{A general end-to-end driving VLA pipeline}
    \vspace{-4.5mm}
    \label{fig:vla-driving-pipeline}
\end{figure}


\textbf{Setup.} We run inference on Alpamayo-R1-10B
and Alpamayo~1.5-10B~\cite{nvidia2025alpamayor1}, leveraging FlashDrive's
streaming inference~\cite{li2026flashdrive}, on the first 100 clips of the
PhysicalAI-AV evaluation set~\cite{nvidia2025physicalaiav} with one model call (a \emph{window}) every \SI{100}{ms} on one H100 GPU. Both models see four cameras: front-wide (FW, \ang{120}), front-tele (FT, \ang{30}), cross-left (CL), and cross-right (CR), each giving $18\times10$ tokens, 720 per window. A \emph{stale} token keeps its key-value (KV) entries from an older frame. To find which tokens matter
(\S\ref{sec:system-design}), we use \emph{token patching} on Alpamayo-R1: we leave one block of $3\times2$ tokens stale at a time (120 blocks per window, 500 windows of 50 clips) and measure the \emph{trajectory shift}: the mean distance between the resulting trajectory and the trajectory with all tokens fresh. All runs are deterministic, so all shift comes from staleness. Each window of the 100 clips is also labelled with its ego-motion context from the logged drive (speed, distance driven, heading change and sideways shift over the next \SI{6.4}{s}) and with its environment context: the traffic control, the nearest moving road user, the road, weather and the light of the clip.

\begin{figure}[t]
  \centering
  \includegraphics[width=0.6\columnwidth]{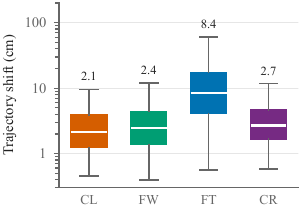}
  \caption{Trajectory shift from each camera's five most important blocks per
  window, with one block stale at a time (50 clips; medians on top).}
  \label{fig:empirical_camera_views}
\end{figure}

\vspace{-2mm}
\subsection{Reasoning Is Not Always Needed}
\label{sec:empirical_reasoning}


After reading the cameras and the prompt, Alpamayo writes a short reasoning between a start-of-reasoning and an end-of-reasoning token, such as ``Stop at the stop line since the straight traffic light is red.'', one token per decode step (sampled with temperature 0.6, top-p 0.98), and then a start-of-trajectory token. The action expert reads the KV entries of everything up to this token, the cameras, the prompt, and the reasoning, to produce the trajectory. Because every reasoning token costs a decode step, the reasoning takes \SI{195}{ms} of the
\SI{290}{ms} window of Alpamayo-R1 without speculative decoding, two-thirds of the time, and \SI{203}{ms} of \SI{299}{ms} for Alpamayo~1.5. Alpamayo explicitly doesn't have the mode to turn on or off the reasoning. Still, since the action expert only needs the cache to end with the start-of-trajectory token, the reasoning can be skipped without retraining: right after the prompt, we feed \texttt{<|cot\_end|>} and \texttt{<|traj\_future\_start|>} through the decode step, as if the model had written them. The reasoning section is then empty, and the action expert reads the same cache as before, minus the reasoning text. Only these two decode steps
remain, so decoding falls to \SI{28}{ms} on both models, and the action head draws the same noise in a given window with and without the reasoning, so every difference comes from the reasoning alone.

\begin{figure}[t]
  \centering
  \includegraphics[width=\columnwidth]{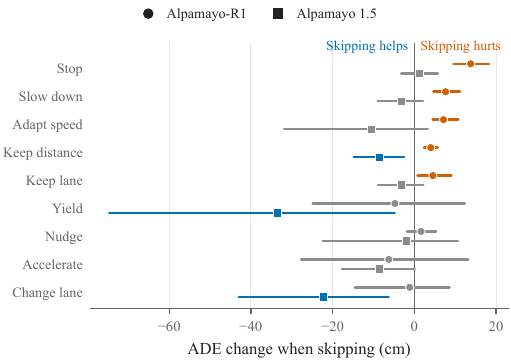}
  \caption{ADE change per window when the reasoning is skipped, by the decision
  the reasoning states (its first words); mean and 95\% interval over clips
  over 100 clips in Alpamayo R1 and~1.5.}
  \label{fig:cot-decision}
\end{figure}

Over the 100 clips, skipping the reasoning raises the ADE of Alpamayo-R1 by only \SI{0.07}{m} (3\%) and even lowers that of Alpamayo~1.5, from \SI{1.59}{m} to \SI{1.54}{m}, where it helps by more than \SI{5}{cm} in 37 clips and hurts in 23. This average hides where the cost lies. Grouping the windows of Alpamayo-R1 by what the car does next in the logged drive, skipping costs most when the car is about to slow down, and little or nothing while it cruises, turns, moves off, or stands still. In these slowing windows, the reasoning starts with ``Stop'' or ``Slow'' in 81\% of the cases, and without it the plan runs \SI{0.9}{m} further. The decision the reasoning writes tells the same story (Fig.~\ref{fig:cot-decision}). On Alpamayo-R1, skipping costs \SI{13.8}{cm} where the reasoning decides to stop, in 30\% of the windows, and \SI{7.7}{cm} where it decides to slow down, but nothing where it decides to accelerate, change lanes, nudge, or yield. Similarly, on Alpamayo~1.5, it costs nothing significant even where the reasoning decides to stop, and it helps where the reasoning decides to keep a distance or change lanes.

\begin{figure}[t]
  \centering
  \includegraphics[width=0.5\columnwidth]{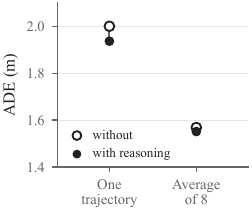}
  \caption{ADE of one trajectory and of the average of eight, drawn from the
  same eight noises with and without the reasoning (Alpamayo-R1, 10 clips).}
  \label{fig:cot-noise}
\end{figure}

The small average gain of the reasoning on Alpamayo-R1 has a different cause. The action head starts each trajectory from random noise, so one window gives trajectories that lie \SI{1.9}{m} apart on average, and part of each trajectory's error is chance. We draw eight trajectories per window from the same eight noises, with and without the reasoning, on 10 clips (Fig.~\ref{fig:cot-noise}). The reasoning brings the eight trajectories closer
together in all 10 clips but leaves their average just as far from the logged path, so its gain of \SI{0.06}{m} comes only from less chance. Averaging the eight trajectories removes much more of it, \SI{0.43}{m}, and after averaging, the reasoning adds only \SI{0.02}{m}, within noise. The reasoning is therefore not a general source of accuracy. It is a decision signal that matters when Alpamayo-R1 must commit to stopping, and elsewhere it mainly makes the action head less random, which averaging does better. A system can skip it in most windows, provided it makes the action head less random in another way.

\textbf{Is the ADE enough?} The ADE measures how close each plan is to the human drive. Most windows only require following the lane, so a small change in mean ADE says little about safety in rare situations. Alpamayo's reasoning
targets this long tail: Alpamayo-R1 reports up to 12\% better planning on hard cases than a separately trained trajectory-only model~\cite{nvidia2025alpamayor1}, and injecting a decision into Alpamayo~1.5's reasoning changes how the car drives in closed loop~\cite{nguyen2026vladrivebench}. We therefore also drive Alpamayo~1.5 in
closed loop where \name, which skips the reasoning, runs against the model with its reasoning and against FlashDrive (\S\ref{sec:eval-closed}, Fig~\ref{fig:eval-closed}).



%% file: contents/4_Design.tex
\begin{figure*}[t]
  \centering
  \includegraphics[width=\textwidth]{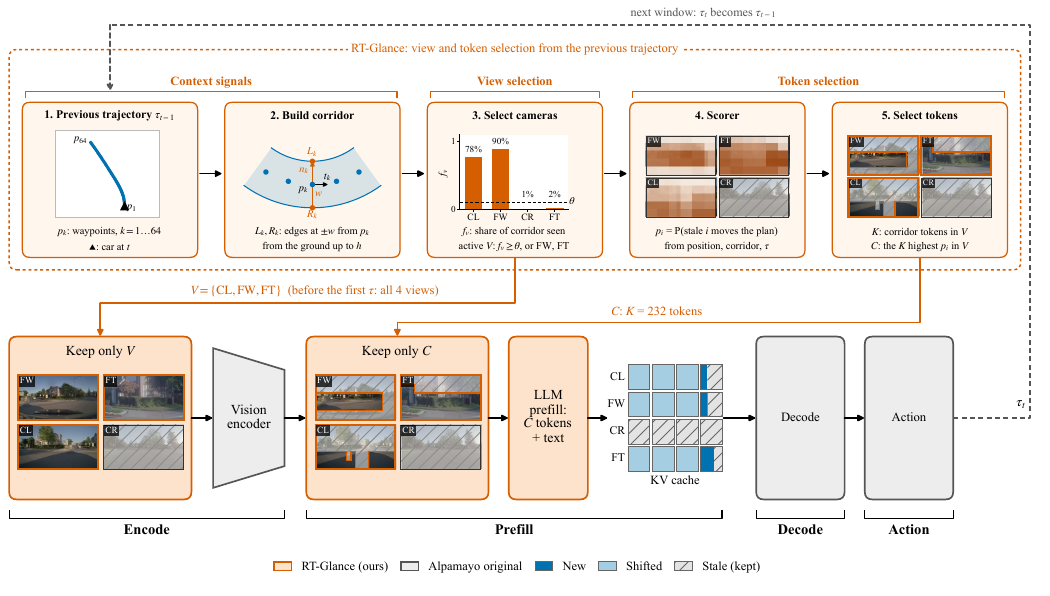}
  \caption{\name in one window $t$. Top: from
  the model's previous trajectory $\tau_{t-1}$, \name builds a corridor,
  projects it into the four cameras and keeps FW, FT, and every camera that sees at
  least a share $\theta$ of it (Algorithm~\ref{alg:views}); in these cameras,
  it selects the tokens on which a point of the corridor's 3D grid falls
  (Algorithm~\ref{alg:window}). Bottom: idle cameras skip the vision encoder,
  and prefill recomputes only the selected tokens; all other key-value
  entries stay stale.}
  \label{fig:system-design}
\end{figure*}

\name turns the driving context into a plan of work for each window (Fig.~\ref{fig:system-design}, Algorithm~\ref{alg:window}). Before the new frames are processed, it decides which cameras to encode and which visual tokens to refresh. Everything else is kept stale: idle cameras skip the encoder, unselected tokens skip prefill, and both keep their KV entries from an earlier frame, so the model still attends to the whole scene. \name then skips the reasoning (\S\ref{sec:empirical_reasoning}) and runs the action head in a single pass. Each part below starts from a measurement on Alpamayo-R1 that motivates it.

\subsection{Context Signals}
\label{sec:design-context}

\begin{figure*}[t]
  \centering
  \includegraphics[width=\textwidth]{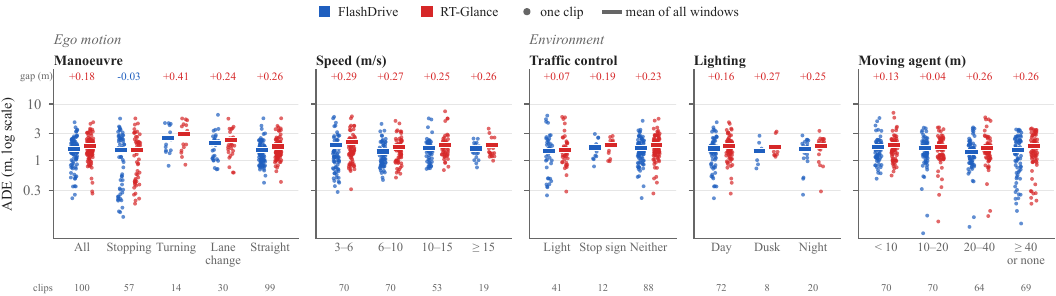}
  \caption{ADE of FlashDrive and \name{} by driving context (Alpamayo-R1, 100
  clips). The gap follows what the car does: it is largest in turns and gone
  when the car stops, while the environment barely changes it. Top: the gap;
  bottom: clips with at least five windows in the context.}
  \label{fig:context-ade}
\end{figure*}

\name reads three signals. The \emph{previous trajectory} $\tau_{t-1}$, moved
by the car's own motion so that it starts at the car's current position ($\tau$), tells where the car is going. The \emph{speed} over the last \SI{0.1}{s}, from odometry, tells whether $\tau$ can be trusted.  The \emph{age} of each token, the number of windows since its last refresh, tells how stale each part of the view is (\S\ref{sec:design-stale}). The first two are ego-motion context, and the third is the model's own state; the first window refreshes everything. The environment context, such as traffic control, other road users, and the light, reaches \name only through the tokens it refreshes. This is enough because the cost of staleness follows the ego-motion context, not the environment (Fig.~\ref{fig:context-ade}).  Against FlashDrive, which refreshes every image frame, \name{} loses the most in turns (\SI{+0.41}{m}),  where the previous plan points away from where the car goes; the loss does not depend on the speed and disappears when the car stops, and the whole scene is refreshed. Near traffic lights, stop signs or nearby road users, it is no larger than elsewhere, and
at dusk and at night only slightly larger. What the car does, known before every window, thus decides where staleness hurts, while what surrounds it matters little.

\subsection{View Selection}
\label{sec:design-views}
Which camera views matter changes with the context. Token patching (\S\ref{sec:empirical_context}) shows that FT matters most (Fig.~\ref{fig:empirical_camera_views}): its five most important blocks shift the trajectory by \SI{8.4}{cm} in the median window, against \SI{2.1}{cm} to \SI{2.7}{cm} for the other cameras, and it carries half of all shift. How much staleness matters at all depends on what the car does: with every token one frame stale, the plan moves by \SI{0.7}{cm} in the median window where the car stands, \SI{49}{cm} where it drives straight, and \SI{61}{cm} where it turns. Since what matters lies where the car is going, \name turns  $\tau$ into a \emph{corridor}: the space the front of the car will pass through along $\tau$, one car wide plus a margin on each side, and from the ground up to the corridor's height $h$ (\SI{1.5}{m}, about the height of a car, so that a vehicle standing on the path falls inside the corridor). \name then projects the points of $\tau$ and of the corridor's two edges on the ground into each camera with the camera's calibration (Algorithm~\ref{alg:views}); a camera that sees at least a share $\theta$ of these points is \emph{active}, and its image is encoded. FW and FT are always active: FW covers the whole area in front of the car, and FT matters most. The cross cameras, CL and CR, are active only in the windows where they see the corridor, as in a turn, and \emph{idle} otherwise: an idle camera skips both the vision encoder and prefill and keeps its stale KV entries, unless the age bound refreshes some of its tokens (\S\ref{sec:design-stale}).

Choosing cameras by context is not new: RT-BEV processes only regions of interest~\cite{liu2024rtbev}, MM-BEV computes fully only objects within braking distance~\cite{liu2026mmbev}, and DriveMoE trains a router that picks the cameras~\cite{yang2026drivemoe}. These are detection pipelines or trained routers, and a skipped camera is not seen at all; \name needs no training, and an idle camera keeps its last KV entries.

\begin{algorithm}[t]
  \caption{View selection}
  \label{alg:views}
  \begin{algorithmic}[1]
    \REQUIRE trajectory $\tau$, calibration of each camera, corridor
      half-width $w$, share $\theta$
    \STATE $E \leftarrow \tau$ shifted sideways by $+w$ and by $-w$
      \hfill\COMMENT{edges}
    \STATE $P \leftarrow$ the points of $\tau$ and $E$, on the ground
    \FORALL{cameras $v$}
      \STATE $f_v \leftarrow$ share of $P$ that projects into the image of $v$
    \ENDFOR
    \RETURN $V \leftarrow \{\mathrm{FW}, \mathrm{FT}\} \cup \{\, v : f_v \ge \theta \,\}$
  \end{algorithmic}
\end{algorithm}

\subsection{Token Selection}
\label{sec:design-tokens}

Within the active cameras, only a few tokens move the plan, and they change from one window to the next, so a fixed mask cannot follow them. The planned path shows where most of them are. The tokens in its corridor are only a third of all tokens, yet they cause 57\% of the shift. The best possible third would cause 78\%, so a better choice exists. \name therefore uses the corridor in two ways. First, it sets the \emph{budget}: \name fills the corridor with a dense grid of 3D points, from the front bumper along $\tau$, across its width, and from the ground up to the corridor's height $h$ ($1.5m$, about the height of a car), projects them into the cameras, and counts the tokens of the active cameras on which at least one point falls. This count $K$ grows and shrinks with the part of the scene the car is about to drive through. Second, the corridor feeds a small learned model, the \emph{Scorer}, which decides which \emph{$K$} tokens to refresh.

For every token $i$ of an active camera, the \emph{Scorer} estimates the probability $p_i$ that keeping $i$ stale moves the plan, from inputs known before the new frames are encoded: where the token lies, how it relates to the corridor, and where the car is going (the speed along $\tau$ and how far $\tau$ ends to the side). \name refreshes the $K$ tokens with the highest $p_i$. The \emph{Scorer} is an ensemble of gradient-boosted decision trees~\cite{friedman2001gbm} that answers one narrow question with a calibrated probability and is cheap enough to score every token in every window. It learns from token patching: each token receives a sixth of its block's trajectory shift, and in every window where the car moves (at least \SI{0.3}{m/s}), a token is labelled important when its shift is in the top quarter of its window. We train it with the log loss on the 50 patched clips outside the evaluation set and choose the number of trees chosen by five-fold cross-validation
split by clip. At the corridor's budget, the \emph{Scorer} captures 62\% of the trajectory shift, against 57\% for the corridor alone, with an expected calibration error of 0.010. Training takes about a minute on a CPU, and the VLA itself is never retrained.

\textbf{Relation to prior token selection.} For robot manipulation, VLA-Cache refreshes the tokens that changed or matter to the task~\cite{xu2025vlacache}; WAM-Cache refreshes them by attention and visual surprise~\cite{ding2026wamcache}, and ActPrune keeps the patches along the arm's
predicted path and deletes the rest~\cite{moon2026actprune}. In driving, LiteVLM, Prune2Drive and MVPruner select cameras and tokens from the text question, image diversity or attention, and delete what they drop~\cite{huang2025litevlm,xiong2026prune2drive,yang2026mvpruner}. \name takes both decisions from the corridor of the previous plan, known before the frame, and keeps every other token stale rather than deleting it.

\begin{algorithm}[t]
  \caption{\name in window $t$}
  \label{alg:window}
  \begin{algorithmic}[1]
    \REQUIRE previous trajectory $\tau_{t-1}$, the car's motion, token ages,
      Scorer $S$, speed $v_{\mathrm{stop}}$, straight path $\sigma$
      (\SI{20}{m}), age bound $N$
    \IF{$t$ is the first window \OR speed over the last \SI{0.1}{s} $< v_{\mathrm{stop}}$}
      \STATE $V \leftarrow$ all cameras; $C \leftarrow$ all tokens
        \hfill\COMMENT{stop context}
    \ELSE
      \STATE $\tau \leftarrow \tau_{t-1}$ moved to the car's current position
      \STATE $V \leftarrow$ Algorithm~\ref{alg:views}$(\tau)$
      \STATE $M \leftarrow$ tokens of cameras in $V$ covered by the corridor of $\tau$
      \IF{$M = \emptyset$}
        \STATE $\tau \leftarrow \sigma$; recompute $M$
          \hfill\COMMENT{straight ahead}
      \ENDIF
      \STATE $p_i \leftarrow S(x_i(\tau, M))$ for every token $i$ of cameras in $V$
      \STATE $C \leftarrow$ the $K = |M|$ tokens with the highest $p_i$ \hfill\COMMENT{budget}
      \STATE $C \leftarrow C\, \cup$ the $\lceil 720/N \rceil$ stalest tokens
        not in $C$; add their cameras to $V$ \hfill\COMMENT{age bound}
    \ENDIF
    \STATE encode the cameras in $V$; prefill the tokens in $C$; all other
      tokens keep their stale KV entries
    \STATE close the reasoning at once; the action head outputs $\tau_t$ in one
      pass, Eq.~\eqref{eq:one-pass}
    \RETURN $\tau_t$
  \end{algorithmic}
\end{algorithm}

\subsection{Limiting Token Staleness}
\label{sec:design-stale}

\name keeps the tokens it does not select stale rather than removing them: a stale token still tells the model what was there a moment ago, while a removed one tells it nothing. Staleness, however, accumulates. A token that is never selected grows older in every window, and plan-driven selection adds a feedback loop: the plan decides what is refreshed, and what is refreshed shapes the next plan. The loop fails in two ways. When the car slows down, its plan shrinks, and its corridor covers fewer and fewer tokens, so the scene goes stale just when the car must decide when to move again, and the model keeps braking on an old view. While the car moves, a wrong plan refreshes only the tokens that agree with it, so the tokens that would correct it, often in the environment the plan ignores, are never refreshed, and neither the speed nor the corridor shows the error. 

We address both failures with three solutions. \emph{Straight ahead}: if the corridor covers no token, \name selects along a straight path \SI{20}{m} ahead, so the road in front of the car stays fresh. \emph{Stop context}: below $v_{\mathrm{stop}} = \SI{3}{m/s}$, \name refreshes the whole scene; a slow car loses little by waiting for a full window, and this is where the plan stops pointing to what matters. \emph{Age bound}: in the other windows, \name also refreshes the $\lceil 720/N \rceil$ stalest tokens over all four cameras, where $N$ is the largest age, in windows, that a token may reach. Taking an $N-$th of the tokens in every window, oldest first, refreshes each token at least once every $N$ windows, so that no token is older than $N$ windows (\SI{2}{s} for $N = 20$). This sweep reaches what a corridor never covers, such as the cross cameras and the rows above the horizon, where lights and signs appear, and breaks the lock of a wrong plan, whatever the plan says.  Bounded staleness keeps KV reuse safe in world action models~\cite{ding2026wamcache}, and periodic refreshes keep token skipping reliable in manipulation VLAs~\cite{luo2026gatenotcache}; here, the bound targets a failure specific to plan-driven selection. \S\ref{sec:evaluation} measures what the safeguards contribute (Table~\ref{tab:ablation}, Fig.~\ref{fig:eval-stale}).

\vspace{-3mm}
\subsection{Skipping the Reasoning}
\label{sec:design-reasoning}

The reasoning takes two-thirds of a window and matters only where the car must decide to stop or slow down (\S\ref{sec:empirical_reasoning}). \name closes the reasoning section at once in every window, by decoding the end-of-reasoning and start-of-trajectory tokens right after the prompt, with no change to the model.  Other work decides when to reason by training. AutoVLA and AdaThinkDrive train a fast, trajectory-only mode and a slow, reasoning mode and reward the
model for choosing well ~\cite{zhou2025autovlavisionlanguageactionmodelendtoend, luo2025adathinkdrive}, and STEER learns this choice without scene-difficulty labels~\cite{zou2026steer}. In language models, prefilling the end of the thinking block, as \name does, was found to keep answers good~\cite{ma2025nothinking}. \name needs no new model, and our study shows where skipping is safe in driving and where it is not.

\vspace{-3mm}
\subsection{The Action Head}
\label{sec:design-action}

\begin{figure}[t]
  \centering
  \includegraphics[width=\columnwidth]{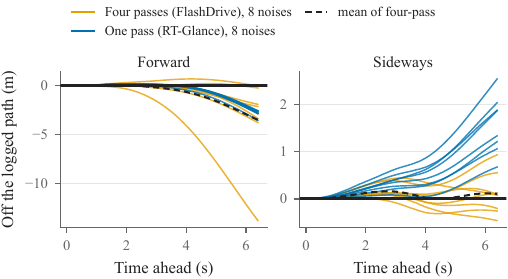}
  \caption{One window (\SI{71}{m} in \SI{6.4}{s}): how far the trajectories of
  eight noises lie from the logged one, along the car's heading and sideways,
  with four passes of the action expert and with one (Alpamayo-R1, FlashDrive's
  expert, every token fresh). Of the 10 clips of \S\ref{sec:eval-onepass},
  the clip whose ADE changes closest to the mean change; of its moving
  windows, the one where the four-pass trajectories lie a median distance
  apart.}
  \label{fig:one-pass}
\end{figure}

Once selection has shrunk prefill and the reasoning is gone, the action head is the largest stage of a window, about \SI{40}{ms}. Its expert reads the language model's KV cache and turns a noise sample $z$ into a trajectory by following a learned velocity field $v$ from $t = 0$ to $1$, one expert pass per Euler step. \name changes the expert and the number of passes. Streaming makes the expert read KV entries computed in earlier windows, which costs \SI{0.16}{m} with the original expert on our runs; FlashDrive repairs this by fine-tuning the expert alone~\cite{li2026flashdrive},
 and \name uses that expert. FlashDrive repairs this by fine-tuning the expert alone~\cite{li2026flashdrive}, and \name uses that expert. FlashDrive then runs four passes, at $t = 0, \frac18, \frac14, \frac78$ (eight Euler steps, four of which reuse the last velocity, which equals one longer step). \name runs one (eight steps, the last seven reusing the first velocity):
 \begin{equation}
  x_1 = z + v(z, 0).
  \label{eq:one-pass}
\end{equation}
The expert is trained on straight paths between noise and trajectories~\cite{liu2023rectified}; a step from $t = 0$ lands on its estimate of the trajectory given $z$. Since $z$ carries no information about the future, this estimate is the expert's average trajectory, while later passes commit it to one random sample. One pass thus removes most of the chance part of the error, which the reasoning only narrows (\S\ref{sec:empirical_reasoning}),  at a quarter of the cost. In practice, it is exact only along the path but not sideways (Fig.~\ref{fig:one-pass}). Along the path, where four passes disagree on the speed, one pass pulls the trajectory onto the four-pass mean. Sideways, where the samples agree more, it drifts. The error along the path is the larger one, so one pass is more accurate than a four-pass sample on average, though less than an exact average (\S\ref{sec:eval-onepass}). FlashDrive could adopt it as well, so we evaluate it as a separate step.

%% file: contents/5_Implementation.tex
We build \name on top of FlashDrive~\cite{li2026flashdrive} by integrating their system optimization, streaming inference, and adaptive-step flow matching to boost inference in our method and report end-to-end latencies and minADE for Alpamayo R1 10B and Alpamayo 1.5 10B on one NVIDIA H100 GPU. The model reads four cameras; each image is resized to $576\times320$ pixels and becomes $18\times10$ visual tokens. The first window prefills four frames per camera sampled at 10Hz, adds only the newest frame of each camera, while the older frames keep their KV cache. The trajectory has 64 waypoints over \SI{6.4}{s}. \name needs no retraining and changes no weights: it adds a selection step before each window to select between tokens and camera views adaptively.

\textbf{Selection.} \name moves the previous trajectory to the car's current position with the car's ego-motion and builds the corridor with a half-width $w$ of half the car's width plus \SI{0.45}{m} and a height $h$ of \SI{1.5}{m}. Points are projected with each camera's intrinsic and extrinsic calibration, and a point counts only if it lies at least \SI{0.5}{m} in front of the lens and inside the image. A camera is active if it sees at least $\theta = 10\%$ of the trajectory and edge points; FW is always active. The 3D grid for token selection starts at the front bumper and has 31 points across the corridor and one every \SI{0.1}{m} in height; along the trajectory its points lie \SI{0.1}{m} apart near the car and up to \SI{1}{m} apart far away. A projected point selects the token whose $32\times32$-pixel patch it falls on. Altogether camera selection, corridor projection and token selection takes about \textasciitilde{6ms} of overhead.

\textbf{Skipping camera views and tokens} The frames of idle cameras are removed before the encoder, and only the KV entries of active cameras shift by a frame, so idle entries stay in place, stale, and are still attended to. Prefill runs only on the selected tokens and the text after them. Each keeps its row of streaming attention mask and its cache position, so it attends to the stale entries and overwrites only its own slots. The selection is an input of a CUDA graph; selections of the same size, padded to a bucket of 32 tokens, share a graph.

%% file: contents/6_Evaluation.tex
We ask how close \name brings a reasoning VLA to real time, at what cost in accuracy and safety, what each of its parts contributes,  how it drives in a closed loop, and whether it carries over to a smaller model on a consumer GPU.

\subsection{Setup}
\label{sec:eval-setup}

\textbf{Models and dataset.} We run Alpamayo-R1-10B and Alpamayo~1.5-10B on the first 100 clips of the PhysicalAI-AV evaluation set~\cite{nvidia2025physicalaiav}, 120 windows of \SI{0.1}{s} each, on one NVIDIA H100 NVL 96GB GPU. \name runs in BF16 on FlashDrive's streaming pipeline with its system optimizations, but without speculative decoding and quantization. With the reasoning and the original action expert, we call this pipeline the \emph{base pipeline}. No evaluation clip is used to train the \emph{Scorers}. We also run Alpamayo 2 Edge~\cite{nvidia2026alpamayo2edge} on a consumer GPU, an NVIDIA RTX 5060 Ti with 16GB of memory~\ref{sec:eval-edge}.

\textbf{Baselines.} We compare \name with the original model with full reasoning, FlashDrive~\cite{li2026flashdrive} with all of its optimizations: KV reuse across frames, speculative decoding, adaptive multi-step flow matching, and W4A8 quantization. The \emph{base pipeline} is the starting point of \name. To measure what each part of \name contributes, we add the parts to the base pipeline one at a time on Alpamayo-R1, in the order of \S\ref{sec:system-design} (Table~\ref{tab:ablation}); the last step gives the full \name. 

\textbf{Metrics.} Latency is the time of the four model stages (encode, prefill, decode, and action), timed with CUDA events over all windows that compile no new CUDA graph. For \name, it also includes the overhead of
selecting the cameras and tokens, which the baselines do not have. We also report the share of windows within the \SI{100}{ms} cycle. The ADE compares one predicted trajectory per window with the logged one over
\SI{6.4}{s}. With one trajectory, it equals the minADE that Alpamayo and FlashDrive report for one sample.  Intervals are 95\% bootstrap intervals over clips of the paired per-clip differences.

\begin{figure}[t]
  \centering
  \includegraphics[width=\columnwidth]{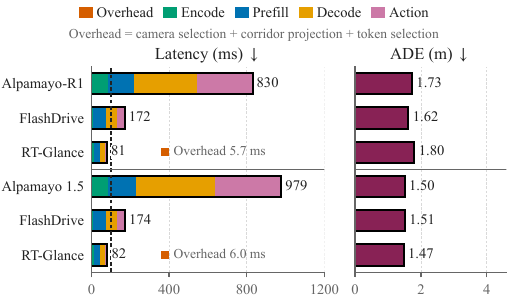}
  \caption{Latency and ADE on Alpamayo-R1 (top) and Alpamayo~1.5 (bottom),
  one H100: the original model, FlashDrive, and \name. Dashed: the
  \SI{100}{ms} cycle.}
  \label{fig:eval-compare}
\end{figure}

\subsection{End-to-End Latency and Accuracy}
\label{sec:eval-e2e}

\begin{figure}[t]
  \centering
  \includegraphics[width=\columnwidth]{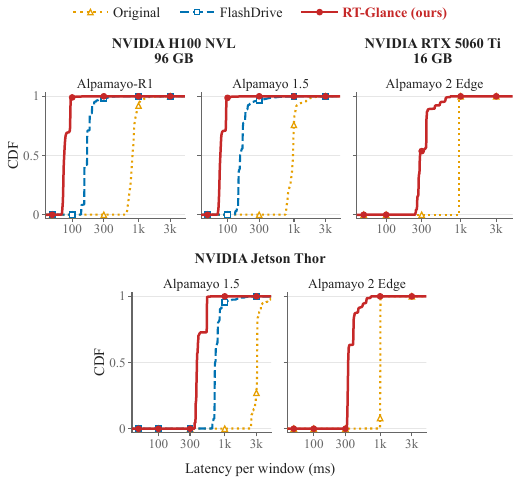}
  \caption{Distribution of the latency per window on each device: the
original model (orange), FlashDrive (blue) and \name{} (red); On the H100, \name{} finishes 99\% of its windows within \SI{100}{ms}, with a median of \SI{76}{ms} on Alpamayo-R1 and \SI{78}{ms} on Alpamayo~1.5, while FlashDrive and the original model finish none.}
  \label{fig:eval-cdf}
\end{figure}

Fig.~\ref{fig:eval-compare} compares latency and accuracy on both models. \name{} is the only method that meets the \SI{100}{ms} deadline. It takes \SI{81}{ms} per window on Alpamayo-R1 and \SI{82}{ms} on Alpamayo~1.5 and completes 99\% of its windows within the deadline on both, while FlashDrive completes none (Fig.~\ref{fig:eval-cdf}). This makes \name{} $2.1\times$ faster than FlashDrive (\SI{172}{ms} and \SI{174}{ms}) and 10 to 12 times faster than the original model (\SI{830}{ms} and \SI{979}{ms}). On Alpamayo~1.5, this speed costs no accuracy: the ADE of \name{} is \SI{1.47}{m}, against \SI{1.51}{m} for FlashDrive and \SI{1.50}{m} for the original model, and neither difference is significant. On Alpamayo-R1, \name{} is as accurate as the original model (\SI{1.80}{m} against \SI{1.73}{m}, within noise) but \SI{0.18}{m} less accurate than FlashDrive (\SI{1.62}{m}), a minimal gap.

\textbf{Open-loop collisions}. The ADE alone does not guarantee safety, so we also report the open-loop collision rate that nuScenes planners use~\cite{hu2023uniad,jiang2023vad} (Table~\ref{tab:eval-collision}). All three methods collide in well under 1\% of the windows. On Alpamayo-R1, \name{} has about twice FlashDrive's rate within \SI{3}{s}, in line with its higher ADE. On Alpamayo~1.5, its rate lies between those of the two baselines, and neither difference is significant.

\begin{table}[t]
  \centering
  \caption{Open-loop collision rate (\%): the share of windows in which the
  car, following the predicted path, overlaps a labelled road obstacle within \SI{1}{s}, \SI{2}{s}
  and \SI{3}{s}, as nuScenes planners report it~\cite{hu2023uniad,jiang2023vad}.}
  \label{tab:eval-collision}
  \setlength{\tabcolsep}{4pt}
  \footnotesize
  \input{figures/tab_collision}
\end{table}

\begin{figure*}[tp]
  \centering
 \includegraphics[width=\textwidth,height=0.8\textheight,keepaspectratio]{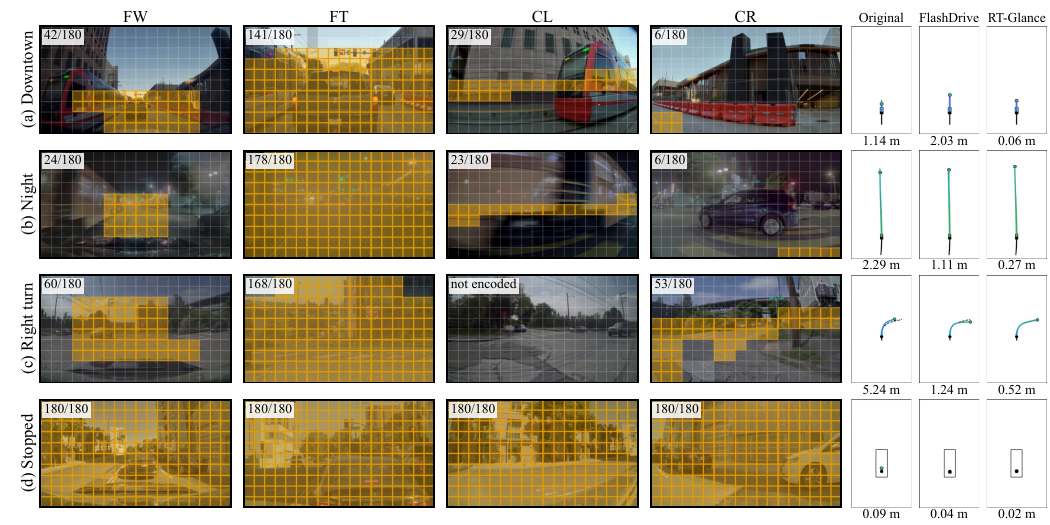}
  \caption{Tokens refreshed by \name{} in four driving contexts on Alpamayo~1.5: (a)~downtown, (b)~night, (c)~right turn, and (d)~stopped. Left: Each row shows the four cameras (FW: front-wide, FT: front-tele, CL: cross-left, CR: cross-right) and the plans of the original model, FlashDrive, and \name{}. Orange tokens denote refreshed tokens; the other tokens keep their KV entries from earlier windows. Right: Bird's-eye view of predicted trajectory (thick colored solid line), ground truth (dashed black line), and ADE below.}
  \label{fig:eval-examples}
\end{figure*}

\subsection{Ablation Study}
\subsubsection{\textbf{What \name{} Refreshes}}
\label{sec:eval-examples}

Fig.~\ref{fig:eval-examples} shows what \name{} refreshes in eight driving contexts, in windows where it plans well. While the car moves, it refreshes 216 to 281 of the 720 tokens, most of them in the front-tele camera, which sees the corridor far ahead. The side cameras follow the path: the cross-left camera is not encoded at all when the car drives next to other cars (a) or turns right (f), and holds 45 refreshed tokens in the left turn (e), while in the lane change to the right (d) the cross-right camera holds 34. When the car stops (h), \name{} refreshes all 720 tokens. In all eight windows, its plan follows the logged path, also at night (c) and next to a tram downtown (b).

\subsubsection{\textbf{What Each Part Contributes}}
\label{sec:eval-ablation}

\begin{figure}[t]
  \centering
  \includegraphics[width=\columnwidth]{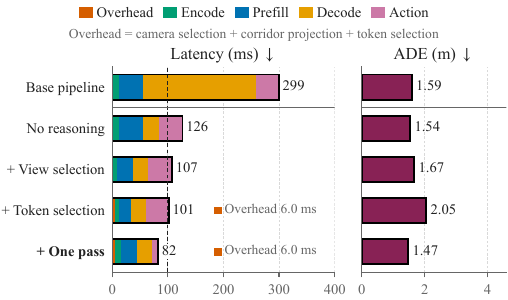}
  \caption{Ablation on Alpamayo~1.5; each row adds one part to the row above. Overall, \name{} achieves a $3.6\times$ speedup and is more accurate. \S\ref{sec:eval-setup}}
  \label{tab:ablation}
\end{figure}

Figure~\ref{tab:ablation} adds the main parts of \name{} to the base pipeline on Alpamayo~1.5. \textbf{Skipping the reasoning} saves the most time, from \SI{300}{ms} to \SI{126}{ms}, and even lowers the ADE by \SI{0.05}{m}. \textbf{View selection} encodes about two of the four cameras and saves another \SI{19}{ms} for \SI{0.13}{m}. \textbf{Token selection} shortens prefill from \SI{29}{ms} to \SI{21}{ms}. \textbf{The one-pass action head} cuts the action stage from \SI{41}{ms} to \SI{11}{ms}; with the safeguards and FlashDrive's expert, the window reaches \SI{82}{ms} and the ADE \SI{1.47}{m}. On Alpamayo-R1, where we also ran these changes one at a time, one pass alone lowers the ADE by \SI{0.23}{m}.

\subsubsection{\textbf{Staleness over a Clip}}
\label{sec:eval-stale}

\begin{figure}[t]
  \centering
  \includegraphics[width=\columnwidth]{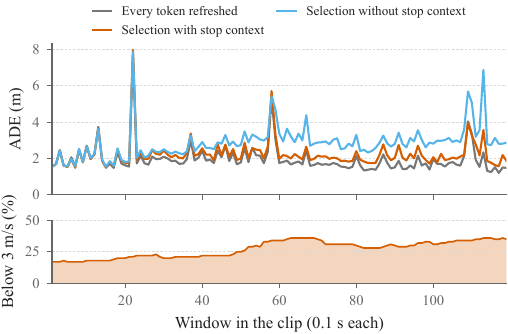}
  \caption{ADE at each window of a clip, mean over the 100 clips (Alpamayo-R1,
  no reasoning). Bottom: share of clips whose car is below \SI{3}{m/s}.
  Without the stop context, selection drifts away from refreshing every token
  as more cars slow down; with it, the error stays level.}
  \label{fig:eval-stale}
\end{figure}

Fig.~\ref{fig:eval-stale} shows why the stop context matters. Without it, the
error of selection grows over a clip, from \SI{2.3}{m} in the first 30 windows
to \SI{3.3}{m} in the last 30, while with every token refreshed it does not
grow. The share of cars below \SI{3}{m/s} grows as well, from 19\% to 33\%,
and these slow windows are where plan-driven selection leaves the scene stale.
With the stop context, which refreshes everything in them, the error stays
level at about \SI{2.2}{m}.

\subsubsection{\textbf{What One Pass Changes}}
\label{sec:eval-onepass}

\begin{table}[t]
  \centering
   \caption{Four passes versus one pass of the action head, with eight trajectories per window from the same eight noises (Alpamayo-R1, 10 clips, no reasoning, all tokens fresh). Forward: along the car's heading.}
  \label{tab:one-pass}
  \setlength{\tabcolsep}{3pt}
  \footnotesize
  \begin{tabular}{lrrr}
    \toprule
    (m) & Four passes & One pass & Mean of 8 four-pass \\
    \midrule
    Gap between two draws & 1.40 & 0.53 & -- \\
    Forward error & 1.45 & 1.22 & 1.19 \\
    Sideways error & 0.48 & 0.72 & 0.43 \\
    ADE & 1.68 & 1.60 & 1.39 \\
    \bottomrule
  \end{tabular}
\end{table}

\S\ref{sec:empirical_reasoning} found that, on average, the reasoning helps mainly by making the action head less random, and that averaging many samples does this better. Averaging, however, multiplies the cost of the action head, which a \SI{100}{ms} deadline cannot afford. One pass gets most of this benefit at a quarter of the cost. With only the action head changed (Table~\ref{tab:one-pass}), its forward error (\SI{1.22}{m}) matches that of the mean of eight four-pass trajectories (\SI{1.19}{m}) rather than that of a single one (\SI{1.45}{m}): along the path, where samples disagree most on the
speed, one pass already returns the average. Sideways it does not, and its error rises by half. One pass therefore takes over the role the reasoning played on average, a less random plan, while cutting the action stage from \SI{41}{ms} to \SI{11}{ms}; inside \name{}, it lowers the ADE by \SI{0.23}{m}
(\S\ref{sec:eval-ablation}).

\subsection{Alpamayo 2 Edge on Edge GPUs}
\label{sec:eval-edge}

\begin{figure}[t]
  \centering
  \includegraphics[width=\columnwidth]{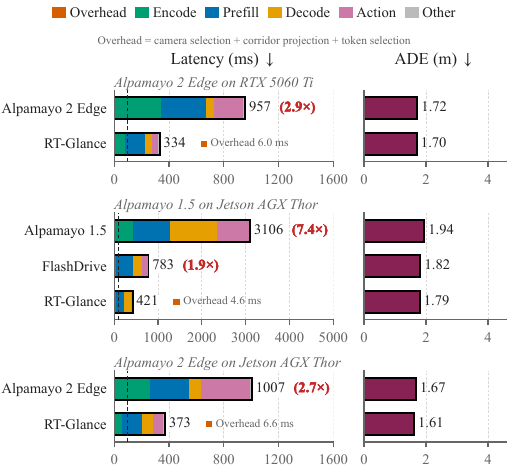}
  \caption{Alpamayo~2 Edge in open loop on one NVIDIA RTX 5060~Ti
  \SI{16}{GB}, and Alpamayo 1.5 on one NVIDIA Jetson Thor.}
  \label{tab:eval-edge}
\end{figure}

To examine whether \name{} generalizes to resource-constrained platforms, we apply it to Alpamayo~2 Edge~\cite{nvidia2026alpamayo2edge}, a 2B-parameter model of the same family designed for in-vehicle deployment, and run it on an NVIDIA RTX 5060~Ti with \SI{16}{GB} of memory (Table~\ref{tab:eval-edge}). Because Edge already decides by itself when to reason, this setting primarily tests the benefit of refreshing only part of the scene.

\name{} accepts a slightly staler view for plans that arrive on time, and our results show where this trade holds. In latency, it holds on the H100: \name{} meets the \SI{100}{ms} deadline in 99\% of the windows, whereas FlashDrive misses it in every window, and almost all of the few windows that \name{} misses come while the car moves. On smaller hardware, the cut is not yet enough: \name{} shortens the step of Alpamayo~2 Edge on an RTX 5060~Ti by $2.9\times$, to \SI{334}{ms}, and even FlashDrive takes \SI{944}{ms} for Alpamayo~1.5 on a Jetson Thor~\cite{li2026flashdrive}; quantizing the language model as FlashDrive does would shorten the prefill and decode that \name{} keeps. In open loop, the trade costs no accuracy on Alpamayo~1.5 and \SI{0.18}{m} on Alpamayo-R1, a gap that lies in the windows where the car moves, most of all in turns (Fig.~\ref{fig:context-ade}).


\begin{figure*}[t]
  \centering
  \includegraphics[width=\textwidth]{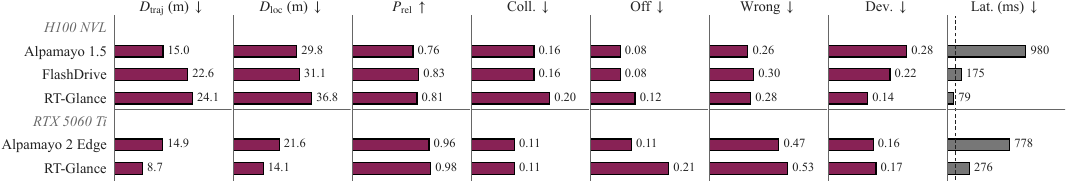}
   \caption{Closed-loop driving in AlpaSim: one
  sampled trajectory per step: Alpamayo~1.5, FlashDrive, and \name{} on one NVIDIA H100 NVL 50 evaluation clips and Alpamayo~2 Edge on a consumer NVIDIA RTX 5060~Ti (\SI{16}{GB} on 20 scenes, the first of the public suite that fit in memory). $D_\mathrm{traj}(m)$ and position $D_\mathrm{loc}(m)$ measure how far the car strays from the logged path; ($P_\mathrm{rel}$) measures how far it progresses along the path, (Coll.) measures collision, (Off) tells if ego leaves the road, (Wrong) is a wrong-lane measure, (Dev.) is plan deviation, and (Lat.) measures model latency~\cite{li2026flashdrive}.}
  \label{fig:eval-closed}
\end{figure*}

\subsection{Closed-Loop Driving}
\label{sec:eval-closed}

Open-loop metrics score each plan against the human driver, but not what happens when the car follows its own plans. We therefore follow FlashDrive's closed-loop protocol~\cite{li2026flashdrive}. In AlpaSim~\cite{nvidia2025alpasim}, the model drives itself through $50$ evaluation scenes from AlpaSim's public suite, with one sampled trajectory per step. We compare Alpamayo~1.5, FlashDrive, and \name{}. On the H100 NVL, \name{} reduces latency by $2.2\times$ compared to FlashDrive (79 vs. 175 ms) while producing more stable plans (Dev: 0.14 vs. 0.22), with modest increases in trajectory and localization errors and a small reduction in progress. 

Collision and off-road rates increase slightly, while wrong-lane events remain comparable. Compared to Alpamayo~1.5, \name{} achieves a $12.4\times$ latency reduction, with higher trajectory and localization errors but comparable progress and safety metrics. On the RTX 5060~Ti, \name{} improves trajectory and localization accuracy over Alpamayo~2 Edge (8.7 vs. 14.9 and 14.1 vs. 21.6) and achieves slightly higher progress (0.98 vs. 0.96), while reducing latency by $2.8\times$ (276 vs. 778 ms). These improvements come with modest increases in off-road and wrong-lane rates, while collision rates remain identical. Overall, \name{} achieves substantial latency reductions with relatively small tradeoffs in closed-loop driving performance.

%% file: figures/tab_collision.tex
\begin{tabular}{lrrrrrr}
\toprule
 & \multicolumn{3}{c}{Alpamayo-R1} & \multicolumn{3}{c}{Alpamayo~1.5} \\
\cmidrule(lr){2-4}\cmidrule(lr){5-7}
(\%) & 1\,s & 2\,s & 3\,s & 1\,s & 2\,s & 3\,s \\
\midrule
Original & 0.09 & 0.13 & 0.50 & 0.10 & 0.12 & 0.40 \\
FlashDrive & 0.10 & 0.11 & 0.42 & 0.09 & 0.09 & 0.21 \\
\name & 0.11 & 0.27 & 0.90 & 0.10 & 0.16 & 0.33 \\
\bottomrule
\end{tabular}

%% file: contents/7_RelatedWork.tex
\subsection{VLA Models for Autonomous Driving}
\label{sec:related-vla-autonomous-driving}
Vision-language-action (VLA) models extend pretrained vision-language 
models (VLMs) to robotic control~\cite{brohan2023rt2,kim2024openvla}. 
NVIDIA's Alpamayo extends this paradigm to autonomous driving by 
integrating Chain of Causation (CoC) reasoning with a flow-matching 
action expert~\cite{nvidia2025alpamayor1}. However, processing 
multi-view visual inputs and autoregressive reasoning incurs substantial 
computational overhead. FlashDrive~\cite{li2026flashdrive} addresses 
this challenge through streaming inference, speculative reasoning 
decoding, adaptive-step flow matching, and quantization, reducing 
Alpamayo's latency from 717 to 151~ms with comparable accuracy. 
Nevertheless, real-time deployment on resource-constrained edge 
devices remains challenging. Complementary to FlashDrive, \name 
leverages driving context to selectively refresh camera views and 
visual tokens, further reducing redundant computation.

\vspace{-2mm}
\subsection{Context-Aware View Selection}
\label{sec:related-view}

Autonomous vehicles do not need to process every camera view equally at every moment. In real-time perception, RT-BEV~\cite{liu2024rtbev} processes only regions of interest and coordinates information across cameras to reduce latency. In VLA-based autonomous driving, DriveMoE~\cite{yang2026drivemoe} trains a routing mechanism to select camera views relevant to the current driving context, while LiteVLM~\cite{huang2025litevlm} selects camera views based on the test query before encoding them. These methods demonstrate the benefits of selective view processing. However, RT-BEV focuses on the detection pipeline, whereas DriveMoE and LiteVLM learn their selection mechanisms during training, so the model does not incorporate omitted views into subsequent processing. In contrast, \name selects camera views for a frozen VLA model without additional training. Specifically, it projects a corridor around the previously predicted trajectory into each camera view and refreshes the views covered by this corridor, while retaining the corresponding key-value (KV) caches from the previous frame for the remaining views.

\vspace{-2mm}
\subsection{Context-Aware Token Selection}
\label{sec:related-token}

VLA-Cache~\cite{xu2025vlacache} refreshes tokens that have changed since the previous frame while reusing the KV caches of unchanged tokens. WAM-Cache~\cite{ding2026wamcache} refreshes tokens based on attention and visual surprise while bounding how long a token can remain stale in world action models. ActPrune~\cite{moon2026actprune} adopts a geometric approach by retaining image patches along the path predicted for the robot arm at the previous step. However, these methods target robotic manipulation, and ActPrune discards unselected patches.  extends geometric selection to autonomous driving while retaining all other tokens. It refreshes tokens whose image regions overlap with the corridor projected into each camera from the previously predicted trajectory, while reusing the KV caches of all other tokens so that the model retains the full scene.

%% file: contents/8_Conculsion.tex
This paper presents \name{}, which shows that the driving context is a new dimension for optimizing driving VLAs: what the car is about to do decides how much a window must recompute, and the model's previous plan gives this context before the window begins. Our empirical study finds that the cost of stale visual tokens follows the car's motion, and that the reasoning matters mainly when the car must stop. \name{} builds on both findings. It refreshes only the cameras and tokens along the planned path, keeps the rest of the scene stale within an age bound, and replaces the reasoning with a one-pass action head, without retraining the VLA. On an H100, \name{} is the first to run Alpamayo-R1 and Alpamayo~1.5 within the \SI{100}{ms} deadline, in 99\% of the windows and $2.1\times$ faster than FlashDrive, at the same accuracy on Alpamayo~1.5.

%% file: contents/9_Appendix.tex
\begin{figure*}[t]
  \centering
  \includegraphics[width=\textwidth]{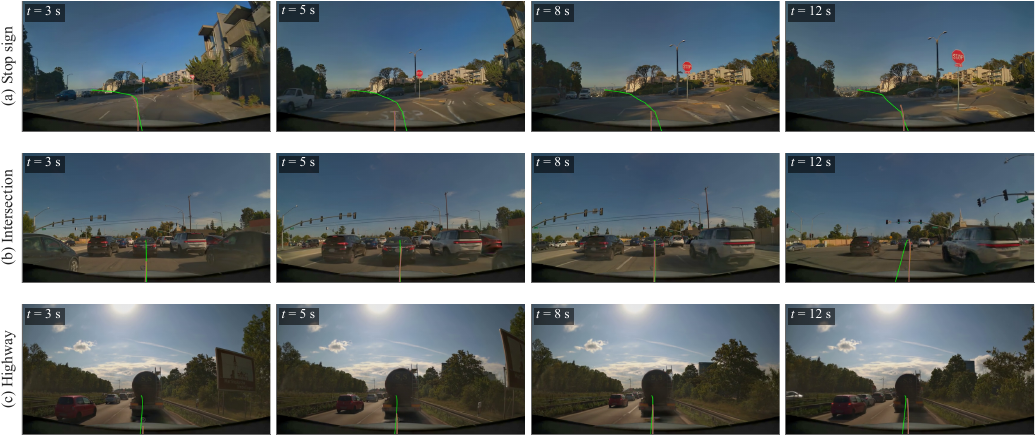}
  \caption{Three closed-loop rollouts of \name{} in AlpaSim,
  front-wide camera. Green: the logged path; Red: the plan of \name{}.
  (a)~\name{} slows to a crawl at a stop sign. (b)~It waits in a queue and
  crosses an intersection; (c)~It follows a truck in stop-and-go highway
  traffic.}
  \label{fig:eval-rollouts}
\end{figure*}

\begin{figure*}[t]
  \centering
\includegraphics[width=\textwidth,height=0.8\textheight,keepaspectratio]{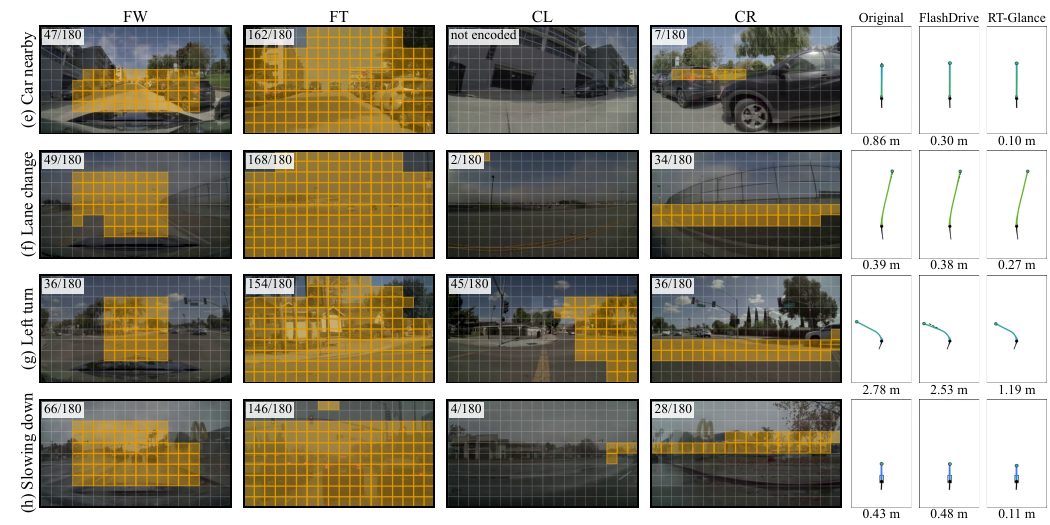}
\caption{More examples of tokens refreshed by \name{} in four driving context, continuing Fig.~\ref{fig:eval-examples}: (e)~a car nearby, (f)~a lane change, (g)~a left turn, and (h)~slowing down. The layout is as in Fig.~\ref{fig:eval-examples}.}
\end{figure*}